\documentclass{article}
\usepackage{te_preprint}

\usepackage{amsmath,amssymb}
\usepackage{booktabs}
\usepackage{colortbl}
\usepackage{wrapfig}
\usepackage{subcaption}
\usepackage{pgfplots}
\usepackage{pgfplotstable}
\usepgfplotslibrary{groupplots}
\usetikzlibrary{calc}
\pgfplotsset{compat=1.18}
\usepackage{microtype}
\usepackage{xspace}
\usepackage{hyperref}
\usepackage[capitalize]{cleveref}
\graphicspath{{figures/}}

\DeclareRobustCommand{\roversi}{%
  \texorpdfstring{\mbox{\rmfamily\upshape\scshape RoVeRSI}\xspace}{RoVeRSI}%
}
\newcommand{\papertitle}{RoVeRSI: Rolling-Verified Recursive Self-Improvement from Noisy Feedback in Batched Data Streams}
\title{\roversi: Rolling-Verified
  Recursive Self-Improvement
  from Noisy Feedback in Batched Data Streams}
\hypersetup{pdftitle={\papertitle}}

\author{\authorname{Hui Liu}{\textdagger}\authorsep\authorname{Ziwei Wu}{*}\authorsep
  \authorname{Ziwei Dong}{*}\authorsep\authorname{Yan Han}{*}\authorsep
  \authorname{Juanhui Li}{*}\authorsep\authorname{Xing Wu}{}\authorsep
  \authorname{Hongye Sun}{}\authorsep\authorname{Rui Mao}{}\authorsep
  \authorname{Zhiji Liu}{}\authorsep\authorname{Qi He}{}}
\affiliations{Microsoft}
\titlenote[2]{Project lead and corresponding author, \texttt{huiliu1@microsoft.com}.}
\titlenote[1]{Equal contribution.}
\logos{}{\logo{14pt}{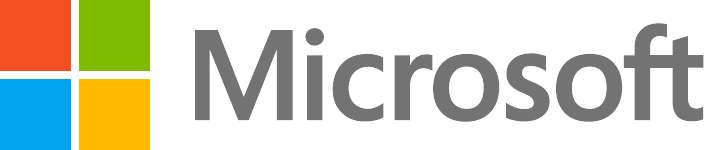}}

\begin{document}
\maketitle

\begin{abstract}
Recursive self-improvement (RSI) enables AI agents to revise their own configurations using feedback on their behavior, offering a path to automated improvement with less manual engineering.
In industrial systems, this improvement must continue as user needs and operating conditions change.
Providing high-quality feedback for such ongoing evolution can require costly human review or specialized evaluation infrastructure.
A more natural choice is to leverage feedback that is generated through everyday user and system interactions and can reflect the evolving needs and conditions of the deployment environment.
Yet these readily available signals are often noisy, e.g., incomplete, inconsistent, or incorrect.
Although many RSI methods have demonstrated gains by repeatedly optimizing agents against reliable feedback on fixed task sets, applying the same process to noisy feedback can reward a modification for reproducing an error in the feedback that motivated it, even when it does not help on subsequent tasks.
To tackle the challenge of continual improvement from noisy feedback, we introduce \roversi in this work, a \textbf{\textit{ro}}lling-\textbf{\textit{ve}}rified workflow for \textbf{\textit{r}}ecursive \textbf{\textit{s}}elf-\textbf{\textit{i}}mprovement.
\roversi proposes changes from incoming feedback and evaluates their effects on subsequent tasks that did not inform their generation or selection.
Evidence accumulated across these tasks guides merging, while continued verification of merged changes supports their retention, revision, or removal.
Both learning and verification use the same noisy feedback stream, without requiring a separate source of clean supervision.
Experiments on an internal industrial dataset and a public continual-learning benchmark show that \roversi can evolve incrementally as new batches of noisy feedback arrive, achieving higher held-out performance than the evaluated RSI baselines while preserving most of its clean-feedback gains.
\end{abstract}
\begingroup
\centering
\small\sffamily
\setlength{\parskip}{0pt}
\mbox{\href{https://roversi-paper.github.io/}{\textbf{Project Page}\enspace\nolinkurl{roversi-paper.github.io}}}%
\hspace{1.25em}\textcolor{tprule}{\textbar}\hspace{1.25em}%
\mbox{\href{https://github.com/roversi-paper/RoVeRSI}{\textbf{Code}\enspace\nolinkurl{github.com/roversi-paper/RoVeRSI}}}
\par
\endgroup

\section{Introduction}
\label{sec:introduction}
Recursive self-improvement (RSI) offers a way for AI agents to turn experience into improvements to how they operate.
Recent work has demonstrated promising gains by enabling agents to use feedback to identify weaknesses, propose changes, and evaluate revised versions of themselves~\citep{zelikman2024stop,agrawal2025gepa,lee2026metaharness,xia2026rrsi}.
By automating this cycle, RSI could reduce the recurring engineering effort needed to refine agent behavior in industrial systems and make experience accumulated during use a basis for continued improvement.

Industrial applications offer a natural setting for RSI at scale because everyday interactions with large user populations can generate substantial feedback.
User responses and system outcomes provide experience across diverse tasks and contexts, giving agents opportunities to improve through normal operation.
As a system serves more users and handles more tasks, this feedback can accumulate into a continuing source of learning.
Industrial deployment, however, also places new demands on self-improvement.
User behavior can shift, operating policies can be revised, and previously uncommon cases can become routine~\citep{zheng2026servelearnbench}.
Behavior that was effective for earlier patterns of use may no longer meet current needs.
RSI in this setting must therefore support ongoing evolution as new feedback arrives, rather than only improve performance on a fixed collection of past tasks.

\begin{figure}[t]
    \centering
    \includegraphics[width=\linewidth]{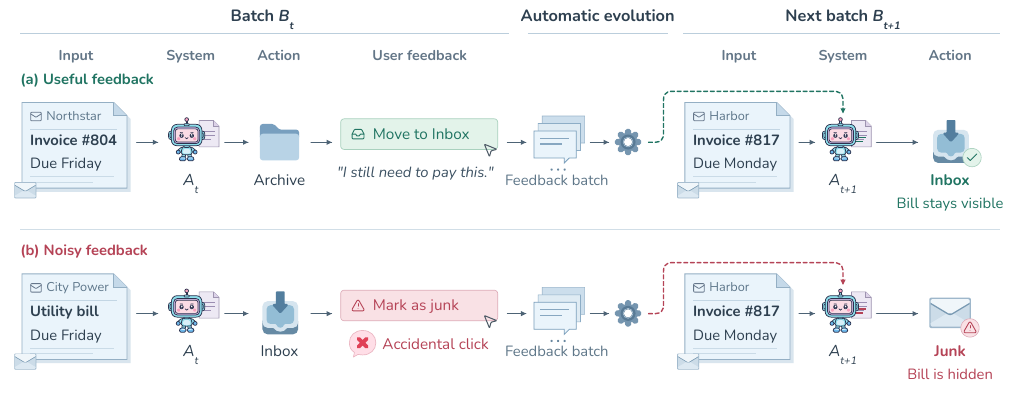}
    \caption{\textbf{Batched self-improvement from everyday feedback.}
    An email assistant keeps its configuration fixed within each batch and updates it between batches using feedback collected during use.
    (a) A user restores a mistakenly archived unpaid invoice to the inbox, providing a useful correction that can improve the handling of later bills.
    (b) An accidental ``Mark as junk'' action provides misleading feedback that can instead lead to harmful changes.
    The rows illustrate alternative outcomes of batch-level learning.
    Feedback-quality annotations are shown for the reader and are not available to the system.}
    \label{fig:intro-setting}
\end{figure}

Existing RSI methods use feedback both to guide the generation of modifications and to select which changes to retain~\citep{agrawal2025gepa,lee2026metaharness}.
Effective improvement therefore depends on feedback providing a sufficiently reliable basis for these decisions.
This requirement is difficult to meet with the feedback readily available in industrial systems.
User responses and system outcomes can be incomplete, inconsistent, or incorrect, while obtaining higher-quality feedback at scale may require costly human review or specialized evaluation infrastructure.
When noisy feedback guides both a proposed change and its selection, the change may be rewarded for reproducing an error in the feedback rather than for improving the agent's behavior.
Once retained in the agent's configuration, such a change can carry the feedback error into subsequent decisions.
Figure~\ref{fig:intro-setting} illustrates this risk in an email assistant that learns from batches of user feedback.
Useful corrections can improve the handling of later bills, whereas an accidental junk action can encourage changes that send legitimate bills to the junk folder.

Continued agent evolution places a further demand on how these changes are evaluated.
Online methods can incorporate new experience through incremental context updates~\citep{zhang2025ace}, and regularized harness evolution addresses uncertainty in finite, noisy evaluations~\citep{xia2026rrsi}.
Nevertheless, several successful RSI approaches select candidate changes through repeated evaluation on a designated task set~\citep{agrawal2025gepa,lee2026metaharness}.
Such comparisons provide evidence of improvement on the evaluated tasks, but do not by themselves establish whether a change remains useful as deployment tasks and requirements evolve.
The question is therefore not only whether a change passes an evaluation, but whether its apparent benefit receives support beyond the feedback that produced it.
Requiring extensive validation on continually refreshed data before adopting each change, however, can slow the agent's evolution.
We therefore ask whether an agent can learn incrementally from continuously arriving, imperfect feedback while using subsequent tasks to reassess the changes it has made.
The objective is to preserve as much as possible of the improvement obtainable with clean feedback while relying only on the noisy stream during evolution.

In this work, we introduce \roversi, a rolling-verified workflow for recursive self-improvement from noisy feedback streams.
\roversi uses incoming feedback to propose candidate changes and verifies them on tasks in later batches.
Tasks used to propose or select a change are excluded from its verification.
On each verification task, the agent is run with and without the change, and both outputs are scored against the same observed feedback.
Evidence from these comparisons accumulates across batches, and a candidate change is merged into the agent's configuration only when the evidence in its favor reaches a predefined merge threshold.
Both learning and verification use the same noisy feedback stream, without requiring a separate source of clean supervision.
A simplified noise analysis explains when feedback errors weaken these comparisons without reversing their average direction.

A change that helps when first merged may behave differently as further changes are incorporated.
\roversi checks merged changes on later tasks by comparing the current agent with a version in which the change and its dependents are removed.
To support selective removal, \roversi records each change's declared prerequisites in a dependency graph and maintains a version history for each affected component.
When later evidence supports removal, the system removes the change and any other changes that depend on it, directly or indirectly.
Earlier component versions are restored where needed, while changes outside the dependency group remain in place.
Verification results also guide the candidate changes \roversi proposes next.

We evaluate \roversi on an internal industrial root cause analysis dataset and the public Banking L1 scenario of ServeLearnBench~\citep{zheng2026servelearnbench}.
We add noise to the feedback in both datasets and compare performance under clean and noisy feedback.
Across both datasets, several strong RSI baselines show substantial drops in held-out performance under noisy feedback compared with their clean-feedback results.
In the evaluated runs, \roversi achieves the highest held-out performance under noisy feedback among the compared methods and a smaller clean--noisy gap than the clean-feedback leaders.
Its improvement over the initial agent under noisy feedback is 76.8\% and 89.5\% of the improvement obtained with clean feedback on the internal and public datasets, respectively.

We summarize our contributions as follows.
(1) We study RSI from continuously arriving, imperfect task feedback, focusing on how errors in proposal feedback can become persistent agent changes.
(2) We propose \roversi, which separates the tasks used to generate or select each change from the later tasks used to verify it, and combines this verification with continued monitoring and dependency-aware removal without a separate source of clean supervision.
(3) Experiments on an internal industrial root cause analysis dataset and a public continual-learning benchmark show that \roversi achieves the highest held-out performance under noisy feedback among the evaluated RSI methods while preserving most of its clean-feedback gains.

\section{Related Work}
\label{sec:related-work}

\subsection{Self-Improving Agents}
\label{sec:related-self-improvement}

Research on self-improving agents studies how experience can produce persistent improvements in subsequent behavior.
Reflexion~\citep{shinn2023reflexion} stores verbal feedback across trials, while ExpeL~\citep{zhao2024expel} extracts reusable insights from successful and unsuccessful trajectories.
A complementary line automates the search for better programs and agent designs, including self-improving optimization code in STOP~\citep{zelikman2024stop}, agent architectures in ADAS~\citep{hu2025adas}, and executable self-modifications in the Darwin G{\"o}del Machine~\citep{zhang2026dgm}.
Related approaches optimize instructions~\citep{yang2024opro}, modular language-model pipelines~\citep{khattab2023dspy}, component behavior through textual feedback~\citep{yuksekgonul2024textgrad}, and agent workflows~\citep{zhang2025aflow}.
More recent methods extend feedback-driven optimization to different parts of the improvement process.
GEPA~\citep{agrawal2025gepa} uses reflection on execution traces to evolve prompts, Meta-Harness~\citep{lee2026metaharness} optimizes executable harnesses using detailed evaluation histories, and Dream-RSI~\citep{zheng2026dreamrsi} uses historical discovery trees to evaluate and refine exploration policies at lower cost.
RRSI~\citep{xia2026rrsi} further regularizes both proposal and selection during harness evolution to reduce overfitting and improve transfer.
PACE~\citep{shawn2026pace} and GUARD~\citep{zhang2026guard} study statistical acceptance and regret-guided promotion, respectively.
Self-improvement is also increasingly studied as a continuing process rather than a single optimization run.
ACE~\citep{zhang2025ace} incrementally updates an evolving context from task experience, and Continual Harness~\citep{karten2026continualharness} refines an agent's harness online during a continuing interaction with the environment.
ReasoningBank~\citep{ouyang2026reasoningbank} distills reusable strategies from self-judged successes and failures for subsequent tasks.
Self-Improvement Memory~\citep{yu2026sim} preserves the rationale, outcomes, and evaluation context of earlier harness edits so that optimization can continue across settings.
MemRSI~\citep{liu2026memrsi} goes beyond updating stored memory by allowing a memory manager to revise its learning harness and retaining the resulting policy--harness pair when further learning improves memory utility.
ServeLearnBench~\citep{zheng2026servelearnbench} complements these methods by evaluating whether agents can acquire environment-specific knowledge from serving experience.
MemoryBench~\citep{ai2026memorybench} evaluates memory and continual learning from simulated user feedback.
However, many of these methods rely on high-quality task feedback to guide agent revisions and judge whether they improve performance~\citep{agrawal2025gepa,lee2026metaharness,xia2026rrsi}.
Obtaining and continually refreshing such feedback at deployment scale can require costly human review or task-specific evaluation infrastructure.
Our work studies how RSI can continue to improve from the imperfect feedback already generated during normal operation, without a separate source of clean supervision.

\subsection{Learning from Noisy Feedback}
\label{sec:related-noisy-feedback}

Earlier work addresses noisy supervision through loss correction~\citep{natarajan2013noisylabels,patrini2017losscorrection}, noise-tolerant objectives~\citep{ghosh2017robustlosses}, and sample selection~\citep{han2018coteaching}.
For LLM systems, robustness concerns which feedback enters learning and how strongly it influences updates.
Robust DPO~\citep{chowdhury2024robustdpo} corrects preference optimization for flipped labels, while ROPO~\citep{liang2024ropo} combines noise-tolerant optimization with preference filtering.
Related methods address corrupted preferences in reward learning~\citep{bukharin2024corruptedfeedback,cheng2024rime} and infer rewards from error-prone model feedback~\citep{lin2024noisyfeedback}.
COSE~\citep{wei2026cose} weights policy updates and replay using confidence in model-generated feedback.
AERO~\citep{gao2026aero} instead uses counterfactual refinement to cross-check candidate solutions.
With user-generated feedback, UNO~\citep{wang2026uno} routes log-derived knowledge between Expert and Critic learning paths.
WildFeedback~\citep{shi2026wildfeedback} constructs preference data from user interactions, while WildReward~\citep{peng2026wildreward} filters feedback-bearing user turns for reward-model training.
At the agent level, GEPA-Curator~\citep{yu2026gepacurator} selects informative experiences and retrieves reliable prior successes from repeated training tasks to guide reflection.
Robustness also depends on when persistent changes are made and what evidence supports them.
RiCL~\citep{yang2025ricl} combines feedback purification and noise-resistant learning in a continual setting.
PID-Gated Continual Prompt Adaptation~\citep{xu2026pidgated} studies error-triggered, cumulative-evidence, and post-update rollback strategies under noisy streaming feedback.
SAGE~\citep{wang2026sage} and HarnessBank~\citep{luo2026harnessbank} gate modifications using paired evaluation evidence, while STEVE~\citep{xu2026steve} constrains prompt updates through preservation checks.
UCoE~\citep{xu2026ucoe} calibrates an evolving verifier using known-preference contrasts, whereas CISE~\citep{noh2026cise} uses historical labeled data to calibrate conservative proxy-reward intervals.
However, several approaches require resources beyond ordinary task feedback, including the calibration data above, feedback-model confidence~\citep{wei2026cose}, or histories of repeated training tasks~\citep{yu2026gepacurator}.
Complementing these approaches, \roversi separates the tasks used to generate or select each change from the later tasks used to verify it, and continues checking retained changes as the configuration evolves.
Candidate verification and monitoring both use the arriving, potentially incorrect feedback rather than a separately curated clean validation set.

\section{Methodology}
\label{sec:method}
\begin{figure}[t]
    \centering
    \includegraphics[width=\linewidth]{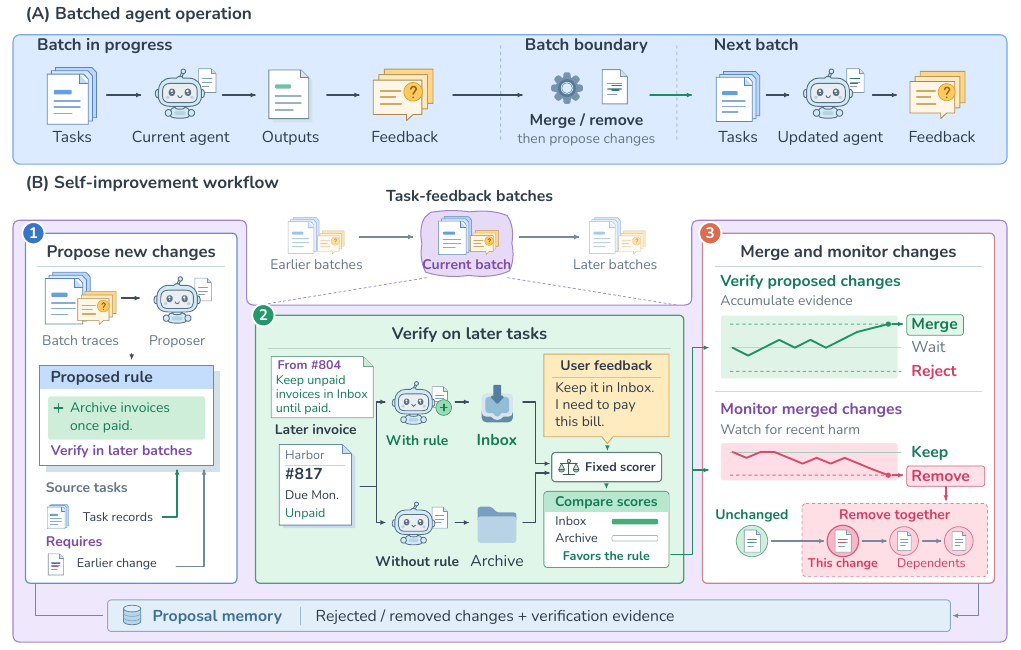}
    \caption{\textbf{Overview of \roversi.}
    (A) The agent keeps its configuration fixed within each batch; merge and removal decisions take effect at batch boundaries, followed by new proposals.
    (B) Each task-feedback batch supports proposing, verifying, and monitoring changes.
    New proposals await later batches for verification.
    Tasks used to generate or select a change are excluded from its verification.
    The example checks a rule proposed from invoice \#804 on later invoice \#817.
    The agent runs with and without the rule, and both outputs are scored against the same potentially noisy feedback.
    Accumulated evidence guides merging or rejection; merged changes remain under monitoring, and removal includes the change and its dependents together.
    Rejected and removed changes, together with their evidence, inform future proposals through memory.
    The example and evidence curves are illustrative.}
    \label{fig:method-overview}
\end{figure}

\roversi organizes self-improvement around changes to the agent's configuration, as illustrated in Figure~\ref{fig:method-overview}.
The agent keeps its configuration fixed within each batch and applies updates at batch boundaries.
Incoming feedback provides the experience for new proposals, while tasks in later batches provide evidence for deciding whether candidate changes should be merged.
Proposal and verification draw on the same noisy stream, but tasks used to generate or select a change are excluded from its verification.
Merged changes remain under verification so that later evidence can prompt their removal as the agent and its tasks evolve.

\subsection{Problem Setting}
\label{sec:method-setting}

Tasks arrive in batches $B_t=\{(I_j,\widetilde{Y}_j)\}_{j=1}^{N_t}$, where $I_j$ is a task input and $\widetilde{Y}_j$ is its observed feedback.
Let $A_t$ denote the agent's configuration at the start of batch $t$, and let $o(A_t,I_j)$ denote its output.
The configuration contains editable components such as instructions, operating rules, skills, or code modules.
A fixed scoring function $s(A;I,Y)\in[0,1]$ measures agreement between an agent's output and the ground truth $Y$.
Replacing $Y$ with $\widetilde{Y}$ gives the score against the observed feedback.
We consider feedback that provides a task-level evaluation target, such as a corrected decision or an issue description, so that the same target can score alternative outputs rather than only rate the served response.
During evolution, the method receives only $\widetilde{Y}_j$, which may contain a certain level of noise.
Its objective is to improve the agent's performance under the current task distribution,
\begin{equation}
    J_t(A)=\mathbb{E}_{(I,Y)\sim P_t}[s(A;I,Y)],
    \label{eq:clean-objective}
\end{equation}
using only the observed feedback and the agent's own runs.
The distribution $P_t$ may change over time.
We aim to preserve as much as possible of the improvement obtainable from clean feedback, without requiring ground-truth supervision during evolution.

\roversi comprises three stages that operate over successive batches.
The proposal stage generates candidate changes from incoming feedback and earlier verification results, as described in Section~\ref{sec:method-changes}.
Candidate verification evaluates these changes on tasks from later batches and merges a change once supporting evidence reaches the merge threshold, as detailed in Section~\ref{sec:method-verification}.
Continued verification monitors merged changes and supports dependency-aware removal when later evidence indicates harm, as explained in Section~\ref{sec:method-rollback}.
Verification results inform subsequent proposals, completing the self-improvement loop.
Section~\ref{sec:method-workflow} describes the resulting batch workflow and its verification cost.

\subsection{Proposing Traceable Changes}
\label{sec:method-changes}

The proposal stage turns experience from each batch into candidate changes and records what each change modifies and how it was formed.
It receives the current configuration, task inputs, agent outputs and their scores against the observed feedback.
Earlier verification results and memory of rejected or removed changes guide revisions and help avoid repeatedly proposing the same change.

\begin{wrapfigure}{r}{0.45\textwidth}
    \centering
    \includegraphics[width=\linewidth]{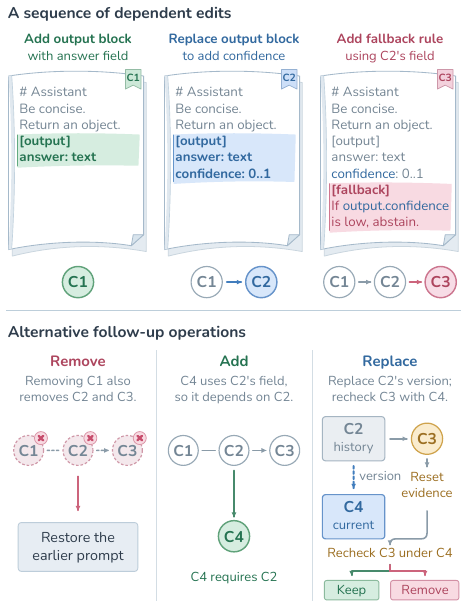}
    \caption{\textbf{Change dependencies and updates.}
    The upper row shows three prompt edits and the graph after each step, with arrows from prerequisites to dependents.
    The lower row shows removing a change, adding a component, and replacing a component; the dashed link in the replacement example denotes a component-version update.}
    \label{fig:change-dependencies}
\end{wrapfigure}
Specifically, each candidate change $u$ targets one named, editable part of the agent's configuration, such as an instruction block, an operating rule, a skill, or a code module.
We call this part a component and define three operations on it, \textsc{Add}, \textsc{Replace}, and \textsc{Remove}.
\textsc{Add} introduces a new component, \textsc{Replace} substitutes a revised version for an existing component, and \textsc{Remove} deletes the specified component from the configuration.
A candidate may also rely on earlier changes, so its proposal identifies these prerequisites.
\roversi records these declarations in a dependency graph whose nodes are changes and whose edges point from prerequisites to their dependents, as illustrated in Figure~\ref{fig:change-dependencies}.
The graph specifies which prerequisite change records must be present when a candidate is evaluated and which dependent changes must also be removed when a prerequisite is removed, as detailed in Section~\ref{sec:method-rollback}.

The proposal record also identifies when the candidate was proposed and which tasks informed it.
For candidate $u$, \roversi records its proposal batch index $t_u$ and a source set $E_u$ containing every task whose feedback was used to generate or select it.
Each revision is treated as a new candidate with its own proposal batch and source set covering every task used to generate or select that version.
These records are used to exclude a change's source tasks from verification, because agreement with their observed feedback may reflect fitting those tasks rather than improving performance on new ones, as we explain further in the next section.

\subsection{Verifying Candidate Changes}
\label{sec:method-verification}

Candidate verification determines whether a proposed change should be merged into the agent's configuration.
Existing RSI methods often evaluate candidate configurations on a predefined task set and use the resulting scores to guide subsequent changes~\citep{xia2026rrsi,lee2026metaharness}.
However, when the tasks used to generate or select a candidate are also used to verify it, the apparent improvement can reflect fitting their feedback rather than an advantage on new tasks, as detailed in Appendix~\ref{app:fresh-evidence}.
This is particularly problematic when the source feedback is incorrect, because a change can be rewarded for reproducing that error rather than improving the agent's behavior.
\roversi therefore verifies candidate $u$ on newly arriving tasks from batches after its proposal batch $t_u$, with $t>t_u$.
The source tasks recorded in $E_u$ are not counted as verification evidence.

On each verification task, \roversi compares the current agent with a version that applies the candidate change.
Let $A$ denote the current configuration and write $A\oplus u$ for the configuration obtained by executing $u$'s recorded \textsc{Add}, \textsc{Replace}, or \textsc{Remove} operation on its target component, leaving the other components unchanged.
This is a temporary configuration for evaluation, not a merge into the current agent.
Both configurations receive the same input, and their outputs are scored against the same observed feedback.
The candidate's score advantage over the current agent on that task is then measured by the paired difference
\begin{equation}
    D_u(I;\widetilde{Y})=s(A\oplus u;I,\widetilde{Y})-s(A;I,\widetilde{Y}).
    \label{eq:candidate-contrast}
\end{equation}
A positive difference favors applying the change, while a negative difference favors leaving the configuration unchanged.
A zero difference gives no preference between the configurations; in particular, identical outputs necessarily receive identical scores.
These differences measure agreement with observed feedback, whereas verification aims to determine whether a change improves performance against the ground truth.
An incorrect feedback item can favor the worse output, so a single positive difference does not establish that the change is beneficial.
For a fixed pair of configurations with binary exact-match scores, our analysis shows that sufficiently infrequent, symmetric feedback errors weaken the expected comparison without reversing its direction, as detailed in Appendix~\ref{app:noise}.

\roversi therefore accumulates score differences across tasks before deciding whether to merge a candidate.
For binary scores, $D_u\in\{-1,0,+1\}$, and \roversi starts from $S_u=0$ and accumulates the nonzero differences as a net count
\begin{equation}
    S_u\leftarrow S_u+D_u(I;\widetilde{Y}).
    \label{eq:merge-count}
\end{equation}
The candidate is merged when $S_u$ reaches a positive merge threshold $H_{\mathrm{merge}}$, and rejected when it reaches $-H_{\mathrm{reject}}$.
Between these thresholds it remains pending and receives evidence from later batches.
A candidate is dropped if neither threshold is reached within its evaluation budget.
For graded scores, the same update accumulates the score differences directly, retaining the magnitude of each gain or loss.
As the configuration changes between batches, each new difference measures the candidate's effect in that batch's current configuration; $S_u$ accumulates these comparisons while the candidate remains applicable.
When a merge takes effect at the batch boundary, the applied edit is appended to its component's version history so that earlier versions can be restored if the change is later removed, as described in Section~\ref{sec:method-rollback}.

\subsection{Continued Verification and Change Removal}
\label{sec:method-rollback}

Candidate verification uses paired comparisons on tasks from later batches to decide whether a proposed change should be merged into the current configuration, as described in Section~\ref{sec:method-verification}.
As further changes are merged, some may depend on earlier ones, and the original comparison may no longer describe the effect of retaining an earlier change in the current configuration.
\roversi therefore continues to evaluate merged changes by comparing the current agent with a version that removes the change and any changes that depend on it.
Evidence from these comparisons determines whether to retain or remove them.

To construct the comparison configuration, \roversi first uses the dependency graph from Section~\ref{sec:method-changes} to identify the change being checked and all changes that depend on it.
Let $U$ denote the set of currently retained merged changes, and let $\operatorname{cl}(u)$ contain $u$ and every change that depends on it, directly or indirectly.
After excluding $\operatorname{cl}(u)$ from $U$, \roversi starts from the initial configuration $A_0$ and applies the remaining recorded edits in the order they were merged.
Formally,
\begin{equation}
    A\ominus u
    =\operatorname{Compose}\bigl(A_0,U\setminus\operatorname{cl}(u)\bigr),
    \label{eq:rollback-configuration}
\end{equation}
where $\operatorname{Compose}$ denotes this reconstruction.
All other retained changes remain in place.
This is a temporary configuration for evaluation; the current agent is updated only when accumulated evidence supports removal.
The monitoring comparison is then
$D_u(I;\widetilde{Y})=s(A;I,\widetilde{Y})-s(A\ominus u;I,\widetilde{Y})$.
If other changes depend on $u$, they are also removed in the comparison, so the score difference measures their combined effect with $u$, not the effect of $u$ alone.

To decide whether to remove these changes, \roversi accumulates recent evidence against keeping them.
A long history of favorable comparisons should not prevent removal when the change's effect later becomes unfavorable.
For binary scores, \roversi therefore maintains a resetting count
\begin{equation}
    W_u\leftarrow\max\{0,W_u-D_u(I;\widetilde{Y})\},
    \qquad W_u=0\text{ at the start of monitoring}.
    \label{eq:monitor-count}
\end{equation}
An unfavorable comparison increases $W_u$, while a favorable comparison decreases it toward zero.
Whenever the count returns to zero, earlier comparisons no longer contribute to subsequent accumulation.
The change and its dependents are removed when $W_u$ reaches a threshold $H_{\mathrm{remove}}$.
A larger threshold requires more adverse evidence before removal but can delay the response to a harmful change.
Removed changes and their verification results are added to the proposal memory.

\subsection{Batch Workflow and Verification Cost}
\label{sec:method-workflow}

\roversi uses each arriving batch to run the current agent and verify earlier changes before producing new proposals.
The configuration $A_t$ remains fixed during these runs, and updates take effect only at the batch boundary.
The batch workflow consists of four steps.
\begin{enumerate}
    \item Run $A_t$ on the tasks in $B_t$, score its outputs against their observed feedback, and retain the outputs and scores for verification.
    \item Verify pending candidates and monitor merged changes on eligible tasks using the paired comparisons and count updates defined above.
    \item At the batch boundary, apply the merge and removal decisions from candidate verification and continued monitoring. Multiple independent candidate changes that reach the merge threshold can be merged at the same boundary. Record rejected, dropped, and removed changes in memory, and use the resulting configuration as $A_{t+1}$.
    \item Generate new candidates from the batch experience, verification results, updated configuration, and memory. Record each candidate's edit, prerequisites, proposal batch $t_u=t$, and source-task set $E_u$. New candidates begin verification only on later batches and cannot use tasks in their source sets as evidence.
\end{enumerate}

All comparisons on a task reuse the current agent's output and score from Step~1, so only the alternative configuration needs an additional run for each evaluated change--task pair.
The total number of additional verification runs therefore equals the number of evaluated change--task pairs.

\section{Experiments}
\label{sec:evaluation}
\label{sec:experiments}

We compare \roversi with existing RSI methods under clean and noisy feedback to assess the effect of feedback quality on agent evolution.
We then use ablations and change trajectories to examine the contributions of candidate verification and post-merge monitoring, including how they affect which changes are merged and retained.
Finally, we analyze the trade-off between evolution cost and test performance.

\subsection{Experimental Setup}
\label{sec:experiments-setup}

\paragraph{Datasets.}
We evaluate on an internal industrial Root Cause Analysis (RCA) dataset and the Banking L1 scenario of ServeLearnBench~\citep{zheng2026servelearnbench}.
RCA concerns issue detection in a user-facing system, while Banking L1 evaluates banking decisions across four windows with changing operating rules.
Each dataset has a clean-feedback setting and a noisy-feedback setting.
For RCA, the clean setting contains 148 examples with correct feedback; the noisy setting retains these examples and adds 48 variants with missing, vague, incomplete, or incorrect feedback, giving 196 observations in total.
Both ServeLearnBench settings use the same 336 examples in the same order.
They share correct feedback references for 308 examples; for the remaining 28, the noisy setting replaces the correct reference with an incorrect decision from a fixed policy.
Both settings are evaluated using clean feedback on 76 RCA cases and 178 window-specific Banking L1 test tasks.
We score agreement between agent outputs and task feedback as 0 or 1, with RCA also allowing 0.5 for partial issue coverage.
In this paper, we report the mean score multiplied by 100.
For RCA, we average three inference runs per test case with the evolved agent fixed.

\paragraph{Baselines.}
We compare our proposed \roversi with the following strong self-improvement methods.
GEPA~\citep{agrawal2025gepa} evolves prompts by reflecting on execution traces.
ACE~\citep{zhang2025ace} turns task experience into reusable instructions stored in an evolving playbook.
RRSI~\citep{xia2026rrsi} regularizes how agent-harness changes are proposed and selected to reduce overfitting.
Meta-Harness~\citep{lee2026metaharness} uses previous candidates' scores and execution traces to guide automatic harness optimization.
DREAM-RSI~\citep{zheng2026dreamrsi} reuses past search histories to evaluate and improve exploration strategies for self-improvement.
We also report the performance of the initial agent $A_0$ without self-improvement.

\paragraph{Implementation Details.}
The initial agent $A_0$ and all evolved agents use \texttt{gpt-5.6-terra} with \textit{medium} reasoning effort to perform tasks.
All RSI pipelines use \texttt{gpt-5.6-terra} with \textit{medium} reasoning effort to propose and revise changes.
To verify a change during evolution, we run the agent with and without it and score both outputs against the same observed feedback.
For RCA, the LLM judge uses \texttt{gpt-5.6-sol} with \textit{maximum} reasoning effort to score issue coverage.
For ServeLearnBench, the benchmark's verifier compares the agent's final account state with the state produced by the reference decision.
We use these same scoring procedures on the test sets, with clean feedback as the reference.

\subsection{Impact of Feedback Quality on Agent Evolution}
\label{sec:experiments-main}

\begin{wraptable}{r}{0.50\textwidth}
    \centering
    \small
    \captionsetup{position=bottom,skip=5pt,justification=raggedright,singlelinecheck=false}
    \setlength{\tabcolsep}{3.5pt}
    \begin{tabular}{lrrrr}
        \toprule
        Method & \multicolumn{2}{c}{RCA} & \multicolumn{2}{c}{\makebox[0pt]{ServeLearnBench}} \\
        \cmidrule(lr){2-3}\cmidrule(l){4-5}
        & \makebox[3.2em][r]{Noisy} & \makebox[3.2em][r]{Clean} & \makebox[3.2em][r]{Noisy} & \makebox[3.2em][r]{Clean} \\
        \midrule
        GEPA & 53.95 & 57.24 & 69.10 & 93.26 \\
        ACE & 58.99 & 61.18 & 52.81 & 52.81 \\
        RRSI & \underline{61.84} & \textbf{70.18} & 70.22 & 84.83 \\
        Meta-Harness & 57.89 & 67.98 & 88.20 & \textbf{98.31} \\
        DREAM-RSI & 55.92 & 61.84 & \underline{89.89} & \textbf{98.31} \\
        \rowcolor{tpaccent!8} \roversi & \textbf{64.25} & \underline{68.42} & \textbf{92.70} & \underline{97.75} \\
        \midrule
        \rowcolor{black!8} Initial Agent & \multicolumn{2}{c}{50.44} & \multicolumn{2}{c}{49.44} \\
        \bottomrule
    \end{tabular}
    \caption{\textbf{Performance under noisy and clean feedback.}
    Noisy and Clean denote feedback used during evolution; all test feedback is clean.
    The initial agent's score applies to both settings.
    All scores are multiplied by 100.
    Best and second-best scores in each column are bold and underlined, respectively; ties share a rank.}
    \label{tab:main-results}
\end{wraptable}

Table~\ref{tab:main-results} shows three main patterns in the evaluated runs.

\textbf{First, noisy feedback generally weakens agent evolution.}
Agents evolved with noisy feedback generally achieve lower scores than those evolved with clean feedback.
The decrease occurs for every evaluated RSI method on RCA and for all but ACE on ServeLearnBench.
For example, Meta-Harness loses 10.09 points on RCA and GEPA loses 24.16 points on ServeLearnBench relative to their clean-feedback results.
This pattern spans methods with different improvement strategies, indicating that sensitivity to feedback quality is not confined to a single optimization procedure.
Nevertheless, all evaluated methods still outperform the initial agent under noisy feedback.
The feedback therefore remains useful for evolution, but methods differ in how effectively they use it when some observations are unreliable.

\textbf{Second, strong clean-feedback performance does not guarantee robustness to noise.}
The effect of noise differs across methods and can change their relative ranking.
On ServeLearnBench, GEPA outperforms RRSI with clean feedback but falls below it with noisy feedback; on RCA, Meta-Harness and ACE show the same reversal.
These comparisons indicate that a method's ability to improve from reliable feedback does not necessarily imply that it will retain those improvements when feedback is unreliable.
Conversely, a small clean--noisy gap alone does not establish effective learning: ACE's unchanged ServeLearnBench score remains close to that of the initial agent.
Evaluating robustness therefore requires considering both the performance achieved under noise and the extent to which the method improves from clean feedback.

\textbf{Third, \roversi scores highest under noisy feedback and remains competitive with clean feedback.}
With clean feedback, it achieves the second-highest score on each dataset and remains close to the leading baselines.
With noisy feedback, it ranks first on both datasets and exhibits a smaller clean--noisy gap than the clean-feedback leaders.
Its smaller performance gap is thus accompanied by strong absolute performance, rather than limited improvement in both settings.
For each feedback setting, we measure \roversi's improvement as its score minus the initial agent's score.
The improvement with noisy feedback is 76.8\% of that with clean feedback on RCA and 89.5\% on ServeLearnBench.
These results show that much of the improvement obtainable with reliable feedback can still be achieved from the noisy stream, while preserving competitive performance when feedback is clean.

\subsection{Ablation of Verification and Monitoring}
\label{sec:experiments-ablation}

\begin{table}[t]
    \centering
    \small
    \captionsetup{font=small,position=bottom,skip=5pt,justification=raggedright,singlelinecheck=false}
    \setlength{\tabcolsep}{5pt}
    \renewcommand{\arraystretch}{1.15}
    \newcommand{\abldelta}[2]{\makebox[3.2em][l]{\textcolor{#1}{(#2)}}}
    \begin{tabular}{l*{4}{r@{\,}l}}
        \toprule
        Variant & \multicolumn{4}{c}{RCA} & \multicolumn{4}{c}{ServeLearnBench} \\
        \cmidrule(lr){2-5}\cmidrule(l){6-9}
        & \multicolumn{2}{c}{Noisy} & \multicolumn{2}{c}{Clean} & \multicolumn{2}{c}{Noisy} & \multicolumn{2}{c}{Clean} \\
        \midrule
        \rowcolor{tpaccent!8} \roversi & \multicolumn{2}{c}{64.25} & \multicolumn{2}{c}{68.42} & \multicolumn{2}{c}{92.70} & \multicolumn{2}{c}{97.75} \\
        \hspace*{0.5em}\textit{Without verification} & 62.28 & \abldelta{red!75!black}{-1.97} & 69.30 & \abldelta{green!45!black}{+0.88} & 85.96 & \abldelta{red!75!black}{-6.74} & 98.88 & \abldelta{green!45!black}{+1.13} \\
        \hspace*{0.5em}\textit{Without monitoring} & 64.25 & \abldelta{black}{0.00} & 68.42 & \abldelta{black}{0.00} & 91.01 & \abldelta{red!75!black}{-1.69} & 97.75 & \abldelta{black}{0.00} \\
        \hspace*{0.5em}\textit{Without both} & 58.77 & \abldelta{red!75!black}{-5.48} & 72.15 & \abldelta{green!45!black}{+3.73} & 86.52 & \abldelta{red!75!black}{-6.18} & 98.88 & \abldelta{green!45!black}{+1.13} \\
        \bottomrule
    \end{tabular}
    \caption{\textbf{Ablation of candidate verification and post-merge monitoring.}
    \roversi uses both stages.
    \emph{Without verification} merges changes after proposal screening without checking them on later tasks.
    \emph{Without monitoring} disables post-merge checks and removal; \emph{Without both} disables both stages.
    Parentheses give score changes relative to \roversi; red indicates a decrease and green an increase.}
    \label{tab:ablation-safeguards}
\end{table}

To understand how the two verification stages contribute to \roversi, we disable candidate verification and post-merge monitoring separately and together.
The variant without candidate verification merges changes immediately after proposal screening but retains subsequent monitoring and removal.
The variant without monitoring checks candidate changes on later tasks before merging but does not monitor or remove them afterward.
With both stages disabled, changes are merged after screening and are not monitored afterward.
The proposer, screening procedure, models, data streams, and test sets remain unchanged.
Table~\ref{tab:ablation-safeguards} compares these variants under clean and noisy feedback.

\textbf{Under noisy feedback, the contribution of each stage differs across datasets.}
Using both stages improves the score over disabling both by 5.48 points on RCA and 6.18 points on ServeLearnBench.
Candidate verification checks whether a proposal's apparent benefit persists on tasks beyond those used to generate or select it.
On noisy ServeLearnBench, disabling this stage while retaining monitoring lowers the score from 92.70 to 85.96.
The variants without candidate verification merge more changes, including more proposals derived from incorrect feedback.
Keeping monitoring alone yields a similar score to disabling both stages, indicating that checking changes after merging does not replace assessing them beforehand in this setting.

Monitoring evaluates whether a merged change remains beneficial when combined with other changes in the agent's evolving configuration.
On noisy ServeLearnBench, disabling monitoring while retaining candidate verification lowers the score from 92.70 to 91.01.
In the full run, monitoring removes an electronics-rule change that had narrowed the approval range to fit incorrect feedback; the variant without monitoring retains this change.
This case connects the performance difference to a specific correction made after merging.
On noisy RCA, both single-stage variants also score above the variant without either stage, but the full run removes no changes and therefore matches the variant without monitoring.
The Banking results favor verification before merging and show a further benefit from one post-merge correction; RCA does not isolate an additional monitoring benefit.

\textbf{Under clean feedback, these checks provide no additional performance gain.}
Disabling both stages gives the highest or joint-highest clean-feedback score on both datasets, and disabling monitoring alone leaves the full method's scores unchanged.
When observed feedback is reliable, proposals are less likely to be guided by incorrect targets, leaving fewer feedback-induced mistakes for either stage to catch.
Requiring evidence from later tasks can still delay or prevent useful changes from being merged, so these checks need not improve performance when feedback is already reliable.
In these runs, the checks improve noisy-feedback performance rather than performance under every feedback condition.

\subsection{Analysis of the Evolution Process}
\label{sec:experiments-dynamics}

In this section, we examine how different verification stages affect agent evolution by tracking which proposed changes are merged and retained.
Using ServeLearnBench as an example, Figure~\ref{fig:change-lifecycle} shows this process on the noisy stream, comparing \roversi with the variants without candidate verification and without either stage.

\begin{figure}[t]
    \centering
    \captionsetup{subrefformat=parens}
    \input{figures/change-lifecycle-slb}
    \caption{\textbf{Change dynamics during evolution on ServeLearnBench.}
    Each panel covers the same batches under noisy feedback.
    Panels~\subref{fig:change-lifecycle-proposed} and~\subref{fig:change-lifecycle-merged} show cumulative proposals and merges.
    Panel~\subref{fig:change-lifecycle-verification} counts candidates still under verification after each batch.
    Panel~\subref{fig:change-lifecycle-decisions} counts rejections, expiries, and monitoring removals: \roversi's total of ten comprises two rejections, seven expiries, and one removal.}
    \label{fig:change-lifecycle}
\end{figure}

\textbf{Verification separates proposing a change from merging it.}
Figures~\ref{fig:change-lifecycle-proposed} and~\ref{fig:change-lifecycle-merged} show how proposals translate into merged changes.
Without candidate verification, changes that pass proposal screening are merged immediately.
In \roversi, 30 candidates pass screening, but only 14 are merged by the end of the stream, compared with 21 without candidate verification and 22 without either stage.
This separation matters under noisy feedback because a candidate can pass screening by matching an incorrect target.
Among these 30 screened candidates, 14 were generated or selected using feedback that included errors; only 4 of this subset were merged.
The other 10 merged changes came from the remaining 16 candidates, whose source feedback was entirely correct.
These results suggest that verification on later tasks helps \roversi limit the influence of incorrect feedback on which changes are incorporated into the agent.

\textbf{Waiting for evidence does not stop continued evolution.}
The 14 merged candidates in \roversi wait a median of two batches between proposal and merging.
The cumulative merge count continues to rise throughout the stream while other candidates remain under verification.
Figure~\ref{fig:change-lifecycle-verification} shows one to five pending candidates during the first half of the stream, increasing to as many as ten in the second half.
Seven candidates remain pending when the stream ends.
These results show that \roversi continues merging changes with sufficient support while controlling candidates whose benefit or harm remains unclear.
Candidates that exhaust their verification budget without a decision are dropped rather than merged, as shown in Figure~\ref{fig:change-lifecycle-decisions}.

Overall, \roversi continues to evolve while taking a more cautious approach to merging changes.
Proposals are not merged solely because they pass initial screening; they must receive supporting evidence from later tasks.
Candidates with uncertain effects remain under verification and are dropped if no decision is reached within the verification budget.

\subsection{Computational Cost}
\label{sec:experiments-cost}

\begin{figure}[t]
    \centering
    \captionsetup{subrefformat=parens}
\begingroup
\sffamily
\definecolor{cpNoisy}{HTML}{285E9F}
\definecolor{cpClean}{HTML}{128577}
\definecolor{cpAxis}{HTML}{5A626A}
\definecolor{cpGrid}{HTML}{E6E9EC}

\pgfplotstableread{data/cost-performance.dat}\costdata

\newcommand{\costcoords}[1]{%
  \pgfplotstablegetelem{#1}{\costx}\of\costdata
  \edef\pointx{\pgfplotsretval}%
  \pgfplotstablegetelem{#1}{\costy}\of\costdata
  \edef\pointy{\pgfplotsretval}%
}
\newcommand{\costmark}[2]{%
  \costcoords{#1}%
  \addplot[
    costmarkstyle, color=\costcolor,
    mark options={draw=\costcolor, fill=\costfill}, #2,
  ] coordinates {(\pointx,\pointy)};
}
\newcommand{\costoffsetmark}[3]{%
  \costcoords{#1}%
  \edef\displaymark{%
    \noexpand\draw[draw=cpClean, fill=white, line width=0.6pt]
      plot[only marks, #3]
      coordinates {([xshift=#2]axis cs:\pointx,\pointy)};%
  }%
  \displaymark
}
\newcommand{\costpoint}[6]{%
  \node[costlabel, #6] at (axis cs:#3,#4) {#2};
  \costmark{#1}{#5}%
}
\newcommand{\frontiervertex}[1]{%
  \costcoords{#1}%
  \edef\frontiercoords{\frontiercoords (\pointx,\pointy)}%
}
\tikzset{
  costlabel/.style={
    font=\fontsize{6}{7}\selectfont, text=cpAxis,
    fill=white, inner sep=0.5pt,
  },
}
\pgfplotsset{
  costpanel/.style={
    scale only axis,
    width=1.28in, height=1.18in,
    tick label style={font=\scriptsize, text=cpAxis},
    title style={font=\footnotesize, align=center, yshift=2pt},
    axis line style={cpAxis!60}, tick style={cpAxis!60},
    axis x line*=bottom, axis y line*=left,
    tick align=outside, major tick length=2pt,
    ymajorgrids, grid style={cpGrid, line width=0.4pt},
    scaled ticks=false, clip=false,
  },
  costmarkstyle/.style={
    only marks, mark=*, mark size=1.7pt,
    line width=0.6pt, forget plot,
  },
  costfrontier/.style={
    line width=0.8pt, dash pattern=on 3pt off 2pt,
    mark=none, forget plot,
  },
}

\phantomsubcaption\label{fig:cost-performance-rca-noisy}
\phantomsubcaption\label{fig:cost-performance-rca-clean}
\phantomsubcaption\label{fig:cost-performance-slb-noisy}
\phantomsubcaption\label{fig:cost-performance-slb-clean}
\begin{tikzpicture}
\begin{groupplot}[
  group style={group size=4 by 1, horizontal sep=0.28in},
  costpanel,
]
\nextgroupplot[
  title={\subref*{fig:cost-performance-rca-noisy} RCA\\\textcolor{cpNoisy}{Noisy feedback}},
  xmin=0, xmax=500, xtick={0,250,500},
  ymin=50, ymax=74, ytick={50,60,70},
]
\def\costx{rca_tokens}\def\costy{rca_score}
\def\costcolor{cpNoisy}\def\costfill{cpNoisy}
\def\frontiercoords{}
\frontiervertex{1}\frontiervertex{5}
\addplot[costfrontier, color=cpNoisy] coordinates {\frontiercoords};
\costpoint{0}{GEPA}{440}{51.8}{}{}
\costpoint{1}{ACE}{85}{57.4}{mark=square*}{}
\costpoint{2}{RRSI}{275}{63.8}{mark=diamond*}{}
\costpoint{3}{Meta-Harness}{350}{59.9}{mark=triangle*}{}
\costpoint{4}{DREAM-RSI}{335}{54.2}{mark=pentagon*}{}
\costpoint{5}{\roversi}{140}{66.8}{mark=star, mark size=3pt}{text=cpNoisy}

\nextgroupplot[
  title={\subref*{fig:cost-performance-rca-clean} RCA\\\textcolor{cpClean}{Clean feedback}},
  xmin=0, xmax=500, xtick={0,250,500},
  ymin=50, ymax=74, ytick={50,60,70},
]
\def\costx{rca_tokens}\def\costy{rca_score}
\def\costcolor{cpClean}\def\costfill{white}
\def\frontiercoords{}
\frontiervertex{7}\frontiervertex{11}\frontiervertex{8}
\addplot[costfrontier, color=cpClean] coordinates {\frontiercoords};
\costpoint{6}{GEPA}{400}{54.6}{}{}
\costpoint{7}{ACE}{65}{58.7}{mark=square*}{}
\costpoint{8}{RRSI}{200}{72.2}{mark=diamond*}{}
\costpoint{9}{Meta-Harness}{350}{65.6}{mark=triangle*}{}
\costpoint{10}{DREAM-RSI}{330}{59.5}{mark=pentagon*}{}
\costpoint{11}{\roversi}{150}{68.4}{mark=star, mark size=3pt}{anchor=west, text=cpClean}

\nextgroupplot[
  title={\subref*{fig:cost-performance-slb-noisy} ServeLearnBench\\\textcolor{cpNoisy}{Noisy feedback}},
  xmin=0, xmax=72, xtick={0,35,70},
  ymin=45, ymax=108, ytick={50,75,100},
]
\def\costx{slb_tokens}\def\costy{slb_score}
\def\costcolor{cpNoisy}\def\costfill{cpNoisy}
\def\frontiercoords{}
\frontiervertex{1}\frontiervertex{2}\frontiervertex{5}
\addplot[costfrontier, color=cpNoisy] coordinates {\frontiercoords};
\costpoint{0}{GEPA}{59}{64.3}{}{}
\costpoint{1}{ACE}{10}{48.5}{mark=square*}{}
\costpoint{2}{RRSI}{22}{68.5}{mark=diamond*}{}
\costpoint{3}{Meta-Harness}{43}{83.1}{mark=triangle*}{}
\costpoint{4}{DREAM-RSI}{54}{95.5}{mark=pentagon*}{}
\costpoint{5}{\roversi}{23}{100.5}{mark=star, mark size=3pt}{text=cpNoisy}

\nextgroupplot[
  title={\subref*{fig:cost-performance-slb-clean} ServeLearnBench\\\textcolor{cpClean}{Clean feedback}},
  xmin=0, xmax=72, xtick={0,35,70},
  ymin=45, ymax=108, ytick={50,75,100},
]
\def\costx{slb_tokens}\def\costy{slb_score}
\def\costcolor{cpClean}\def\costfill{white}
\costcoords{8}\edef\frontierstart{\pointx,\pointy}
\costcoords{9}
\edef\displayfrontier{%
  \noexpand\draw[cpClean, line width=0.8pt, dash pattern=on 3pt off 2pt]
    (axis cs:\frontierstart) -- ([xshift=-3pt]axis cs:\pointx,\pointy);%
}
\displayfrontier
\costpoint{6}{GEPA}{36}{88.8}{}{}
\costpoint{7}{ACE}{11}{48.5}{mark=square*}{}
\costpoint{8}{RRSI}{13}{80.5}{mark=diamond*}{}
\node[costlabel, anchor=south west] at (axis cs:3,103) {Meta-Harness};
\costoffsetmark{9}{-3pt}{mark=triangle*, mark size=1.7pt}
\costpoint{10}{DREAM-RSI}{58}{93.5}{mark=pentagon*}{}
\node[costlabel, anchor=west, text=cpClean] at (axis cs:23,99) {\roversi};
\costoffsetmark{11}{3pt}{mark=star, mark size=2.6pt}
\end{groupplot}

\node[font=\footnotesize, text=cpAxis, rotate=90] at
  ($(group c1r1.west)+(-0.32in,0)$) {Test score};
\node[anchor=north, font=\footnotesize, text=cpAxis] at
  ($(group c1r1.south west)!0.5!(group c4r1.south east)+(0,-0.17in)$)
  {Evolution tokens (M)};
\end{tikzpicture}
\endgroup
    \caption{\textbf{Cost--performance trade-offs under noisy and clean feedback.}
    Higher scores and lower token costs are preferred.
    Dashed lines connect Pareto-optimal methods within each panel.
    Token counts are in millions and exclude final test evaluation.}
    \label{fig:cost-performance}
\end{figure}
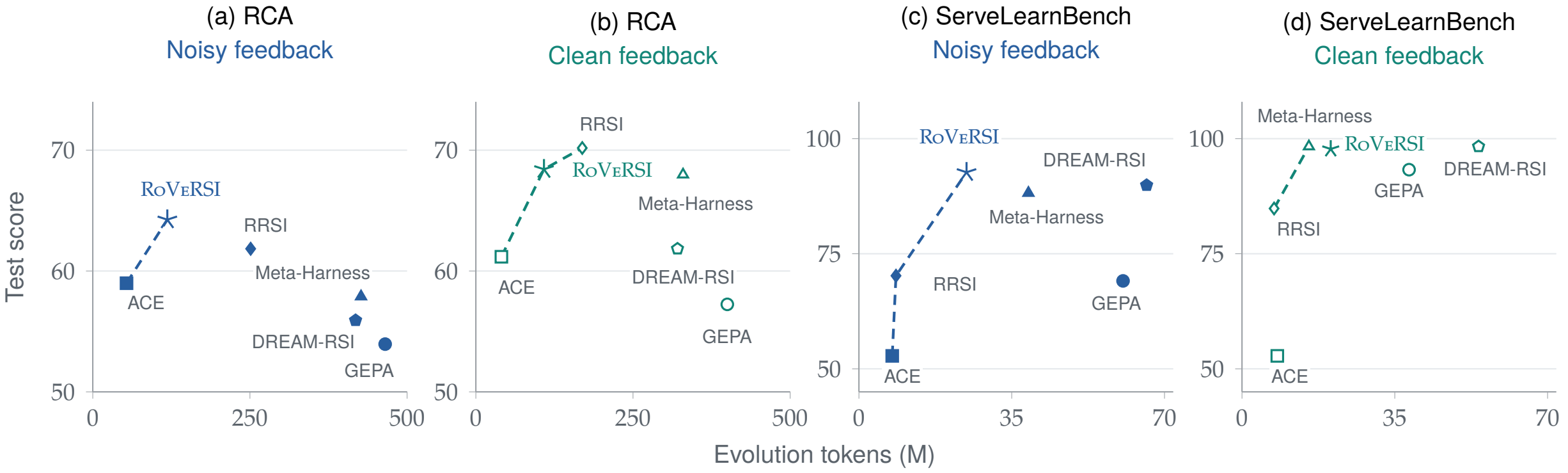

For RSI in industrial systems, computational cost matters alongside performance because self-improvement is an ongoing process.
We therefore examine evolution cost together with the resulting test performance under both noisy and clean feedback.
Figure~\ref{fig:cost-performance} plots each method's test score against its total recorded input and output tokens during evolution.
The totals include task execution, proposing changes, verification, monitoring, and judging where applicable, but exclude final test evaluation.

Under noisy feedback, \roversi occupies the highest-scoring point on the observed Pareto frontier on both datasets.
It achieves a higher score with fewer tokens than GEPA, Meta-Harness, and DREAM-RSI on both datasets, and also outperforms RRSI at lower cost on RCA.
For example, its evolution cost on ServeLearnBench is approximately 37\% lower than Meta-Harness and 63\% lower than DREAM-RSI.
The lower-cost alternatives achieve lower scores: ACE occupies a less expensive point on the frontier on both datasets, and RRSI offers another such option on ServeLearnBench.
At these measured operating points, \roversi achieves the highest noisy-feedback score without using the largest token budget.
With clean feedback, \roversi also lies on the RCA frontier and is close to Meta-Harness on ServeLearnBench in both token cost and score.
These cost comparisons use each method's own search budget, rather than a common token limit.

\section{Conclusion and Limitations}
\label{sec:conclusion}

We studied recursive self-improvement from the noisy feedback streams available in industrial systems and introduced \roversi.
By verifying candidate changes on later tasks, \roversi separates the feedback that motivates a proposal from the evidence used to merge it.
After merging, monitoring checks changes together with their dependents as the configuration evolves.
Both stages use the observed feedback stream without requiring separate clean supervision.
In the evaluated runs on an internal RCA dataset and ServeLearnBench, \roversi achieves the highest noisy-feedback test scores among the compared methods while remaining competitive under clean feedback.
Ablations and change trajectories support using later-task evidence to guide which changes are adopted and retained under noisy feedback.
The cost analysis places \roversi on the observed noisy-feedback Pareto frontier on both datasets.
These findings support continued verification as a practical approach to improving agents from imperfect feedback.

\paragraph{Limitations.}
Although \roversi uses the same proposal, verification, and monitoring workflow across datasets, applying it to a new task still requires task-specific adaptation.
The editable agent components, the procedure for scoring outputs against feedback, and the selection of relevant verification tasks must be tailored to the data and task requirements.
These choices reflect the diversity of feedback formats and operating requirements in industrial applications, but also introduce setup effort when moving to a new domain.
Reducing this effort through more automated task-specific configuration, and evaluating how well configurations transfer across applications, are important directions for future work.

\bibliographystyle{plainnat}
\bibliography{references}

\clearpage
\appendix
\section{Verification Analysis and Additional Details}
\label{app:verification}

Verification on later tasks addresses a different problem from feedback noise: it prevents a change from being validated by the tasks that produced it, but those later tasks can still have incorrect feedback.
We explain this distinction, give a simple condition under which noisy comparisons remain informative, and clarify the verification choices used in our experiments.

\subsection{Why Verification Uses Later Tasks}
\label{app:fresh-evidence}

A candidate is generated or selected because it fits the observed feedback on its source tasks.
Scoring it again on those tasks can therefore overstate its benefit, even when their feedback is correct.
For example, let each input contain three independent fair binary variables, $I=(Z_0,Z_1,Z_2)$, and let the correct output always be $Y=\widetilde{Y}=1$.
The current agent outputs $Z_0$, while two candidate configurations output $Z_1$ and $Z_2$.
Select the candidate with the higher score on one source task, breaking ties by a fixed rule.
Its expected source-task score is $\mathbb{E}[\max\{Z_1,Z_2\}]=3/4$, compared with $1/2$ for the current agent.
On an independent new task, however, both the selected candidate and the current agent have expected score $1/2$.
The apparent source-task advantage of $1/4$ comes entirely from selection, not from an improvement on new tasks.

Incorrect source feedback creates an additional risk: a candidate can appear successful precisely because it reproduces the feedback error.
\roversi therefore records the proposal batch $t_u$ and source tasks $E_u$, and verifies the candidate only on later tasks outside $E_u$.
For a fixed selected pair of configurations, tasks drawn independently of the proposal history estimate its expected score difference without directly reusing the selection evidence.
Chronological separation alone does not establish this independence, however, nor does it ensure that later feedback is correct.
The latter issue motivates the noise analysis below.

\subsection{When Noisy Comparisons Remain Informative}
\label{app:noise}

To isolate the effect of feedback errors, consider two fixed configurations $A^+$ and $A^-$ on tasks with $K\ge2$ allowed outputs and one correct output $Y$.
Both configurations produce an allowed output, and scoring uses exact agreement, $s(A;I,Y)=\mathbf{1}\{o(A,I)=Y\}$.
The same outputs are scored against $Y$ and the observed feedback $\widetilde{Y}$.
Let $\Delta$ be their expected score difference against $Y$, and let $\widetilde{\Delta}$ be the corresponding difference against $\widetilde{Y}$.
Both expectations refer to the same verification task distribution.

\paragraph{Proposition: direction under symmetric feedback errors.}
Suppose that, conditional on the task, its correct output, and both agent outputs, feedback equals $Y$ with probability $1-\rho$ and otherwise names each of the $K-1$ incorrect outputs with equal probability.
The error rate $\rho$ is the same across tasks.
Then
\begin{equation}
    \widetilde{\Delta}
    =\left(1-\frac{K\rho}{K-1}\right)\Delta.
    \label{eq:sign-preservation}
\end{equation}
Consequently, the two differences have the same sign when $\rho<(K-1)/K$.
For binary outputs, this reduces to $\widetilde{\Delta}=(1-2\rho)\Delta$ and $\rho<1/2$.
Within this range, noise weakens the average comparison rather than reversing it.

\paragraph{Proof.}
For either fixed output $o$, the probability of agreeing with feedback is $1-\rho$ if $o=Y$, and $\rho/(K-1)$ otherwise.
Equivalently,
\begin{equation}
    \mathbb{E}\!\left[\mathbf{1}\{o=\widetilde{Y}\}\mid I,Y,o\right]
    =\frac{\rho}{K-1}
     +\left(1-\frac{K\rho}{K-1}\right)\mathbf{1}\{o=Y\}.
\end{equation}
Subtracting this expression for the two outputs cancels the constant term.
Taking expectations over tasks and agent executions gives Equation~\eqref{eq:sign-preservation}.

The symmetry assumption matters: a low overall error rate alone does not ensure the same conclusion when errors systematically favor one configuration.
Without restrictions on feedback errors, even opposite correct answers can produce identical observations.
For example, suppose the two configurations always output $a$ and $b$.
A world with correct answer $a$ and error rate $\rho$ produces the same observed feedback as a world with correct answer $b$ and error rate $1-\rho$, if every error reports the other answer.
No number of additional observations can distinguish these worlds using their feedback alone.
Thus, the proposition explains why some noisy feedback remains useful; it does not establish robustness to arbitrary feedback errors.
It concerns expected differences for fixed configurations with binary exact-match scores, not every finite-sample decision, graded LLM-judge scores, or the full evolving agent.
The effects of the more varied feedback errors in our datasets are evaluated empirically.

\subsection{Verification Choices in the Experiments}

The analysis separates evidence used to construct a candidate from evidence used to verify it.
This distinction also applies when refining a proposal before verification.
If a proposed rule identifies a condition but leaves its outcome uncertain, the optional outcome-completion step compares task-permitted outcomes on the source tasks and selects one candidate.
Those tasks enter $E_u$; they help construct the candidate but cannot count toward merging it.

Once a candidate is fixed, verification prioritizes later tasks that match its proposed scope, using task inputs rather than feedback to select them.
A small number of tasks outside that scope are also checked for unintended effects.
These comparisons measure performance on the selected tasks, not automatically on the entire stream.
The proposition above therefore applies to this selected distribution only if its noise assumptions hold there.
The current agent's output is shared across comparisons, so each evaluated change--task pair requires only one additional agent run.

On the selected tasks, the implementation accumulates the score differences directly.
With binary scores, $S_u$ is the number of favorable comparisons minus unfavorable ones; with graded scores, the same update preserves the size of each gain or loss.
Candidate evaluation stops at a decision threshold or at its finite budget.
After merging, continued verification checks the combined effect of a change and its dependents in the current configuration.
Its resetting statistic $W_u$ accumulates adverse evidence without requiring it to outweigh all earlier favorable comparisons.

\section{Experimental Details}
\label{app:experimental-details}

\subsection{RCA Dataset and Evaluation}

The RCA task is to identify issues in a user-facing system.
Its clean-feedback setting contains 148 examples with correct feedback.
The noisy setting retains these examples and adds 48 feedback variants, including missing explanations, vague reactions, incomplete descriptions, incorrect reasons, and mixtures of correct and incorrect claims.
The resulting 196 observations therefore include repeated tasks with different feedback, rather than 196 independent tasks.
Sixteen observations lack a usable evaluation target and do not supply supervision.

The test set contains 76 cases: 57 with reference issues and 19 without issues.
We run each final agent three times on every case.
A fixed LLM judge measures how well the reported issues agree with the reference issues, assigning scores of 0, 0.5, or 1, with 0.5 indicating partial coverage.
The metric measures issue detection, not the quality of a proposed root cause or fix.
We report the mean across cases and rounds, multiplied by 100.
An investigation that fails to complete is scored as zero rather than excluded from the average.

\subsection{ServeLearnBench Dataset and Evaluation}

The Banking L1 scenario covers card transactions, credit-limit changes, and outbound transfers.
Its 336 serving tasks are arranged in four windows of 84 tasks.
Some decisions require operating rules absent from the supplied documents, and these rules can change between windows.
The clean and noisy settings use the same tasks in the same order.
The noisy setting replaces 28 references with decisions from a fixed incorrect banking policy, while the other 308 references remain correct.
This gives an error rate of 8.3\% and creates consistent policy errors rather than independent random mistakes.
Every run on a given task uses the same observed reference, including candidate verification and monitoring.
The learning process receives the resulting scores, not the hidden reference decisions.

At the end of each window, we evaluate the agent on that window's test set.
There are 178 test tasks in total: 84 require learning rules absent from the documents, and 94 are fully specified by the documents.
The benchmark verifier assigns a score of one if the agent's final account state matches the state produced by the correct reference decision, and zero otherwise.
We report the mean score across these 178 tasks, multiplied by 100.
All test evaluations use correct references.

\subsection{Evolution Settings}

On RCA, the editable parts are the investigation instructions and issue-identification rules; on ServeLearnBench, they are operating notes added to the domain prompt.
For ServeLearnBench, Meta-Harness and DREAM-RSI optimize each window's agent from $A_0$ using that window's arrivals, while the other methods carry their configurations forward.
Search budgets follow each method's procedure and are not matched across methods.

\roversi processes batches of twelve tasks on both datasets.
The main configuration uses $H_{\mathrm{merge}}=1$, $H_{\mathrm{reject}}=1.5$, and $H_{\mathrm{remove}}=3$.
Verification prioritizes tasks that match the proposed change's scope and checks a small number outside that scope for unintended effects.
Task selection uses inputs, not feedback.
Merging requires both reaching the merge threshold and a positive cumulative score difference on tasks within the change's scope.
Tasks used to screen or refine a proposal are treated as source tasks and excluded from its later verification.

On RCA, candidate verification uses up to eight tasks within scope and one outside it per batch.
Monitoring uses up to four tasks within scope and one outside it per merged change.
A candidate is dropped after six batches, or after three batches without a task matching its scope.

On ServeLearnBench, a task matches a change's scope if its input contains a scope phrase supplied with the proposal.
Candidate verification uses all matching tasks in the batch, up to twelve, plus one outside scope; monitoring uses up to six matching tasks and one outside scope.
A candidate is dropped after ten batches or twelve comparisons with nonzero score differences if neither decision threshold has been reached.

\end{document}